\documentclass[sigconf, nonacm]{acmart}

\setcitestyle{open={(},close={)},aysep={,}}

\renewcommand{\abstractname}{Summary}

\DeclareMathOperator*{\argmax}{arg\,max}

\begin{document}

\title{On the Robust Generation of Synthetic Financial Statements}

\author{Alfredo Garrachón Ruiz}
\affiliation{%
  \institution{JPMorganChase}
  \city{Madrid}
  \country{Spain}
}

\author{Tomás de la Rosa}
\affiliation{%
  \institution{JPMorganChase}
  \city{Madrid}
  \country{Spain}
}

\author{Daniel Borrajo}
\affiliation{%
  \institution{JPMorganChase}
  \city{Madrid}
  \country{Spain}
}

\renewcommand{\shortauthors}{Garrachón et al.}

\begin{abstract}
Synthetic financial statements help address limited public data and the rarity of complex capital structures, allowing practitioners to expand training datasets and simulate scenarios. This paper compares modern synthetic generation methods and introduces a shared pre-processing pipeline for financial statements that handles zero-inflated fields and normalization, ensuring a fair comparison. We pay special attention to Bayesian Networks, which encode domain knowledge, enforce accounting rules, and support evidence-conditioned sampling and ``what if?'' simulation. Results show that while deep generative models achieve strong distributional fidelity, Bayesian Networks offer clear advantages in modeling transitions between reporting periods and in scenario simulation.
\end{abstract}


\maketitle

\section{Introduction}

Synthetic data generation has emerged as a critical capability in quantitative finance, where access to large, diverse, and representative datasets is often constrained by regulatory requirements, proprietary restrictions, and the inherent scarcity of extreme events~\cite{assefa2020generating, potluru2024synthetic}. Financial institutions require synthetic data for augmenting limited training sets, generating hypothetical scenarios conditioned on partial observations or a specific company state, stress-testing models, and sharing anonymized data without exposing confidential records. Financial statements---comprising balance sheets, income statements, and cash flow statements---are a particularly compelling target for synthetic generation: they encode rich, structured interdependencies among dozens of line items, are subject to strict accounting identities, and underpin a wide range of downstream tasks including valuation, fraud detection, and regulatory reporting.

Recent advances in deep generative models have transformed the landscape of synthetic tabular data generation. Generative Adversarial Networks~\cite{xu2019modeling}, Variational Autoencoders~\cite{kingma2014auto}, Diffusion models~\cite{kotelnikov2023tabddpm, zhang2024tabsyn}, and LLM-based approaches~\cite{borisov2023language, seedat2024curated} have achieved impressive fidelity on standard benchmarks~\cite{bauer2024comprehensive, fonseca2023tabular}. Yet these methods were designed and validated on generic tabular data, and it is not obvious that any one of them transfers cleanly to generate complete financial statements, where the data are heavily zero-inflated, span many orders of magnitude, must satisfy exact accounting identities, and evolve coherently over time. In practice, no individual technique dominates across all the properties that matter in a regulated financial setting: raw distributional fidelity, computational cost, interpretability, controllability, and the ability to reason about temporal transitions and hypothetical scenario simulation.

Rather than advocating for a single model, this work takes a comparative and pragmatic stance: we study how a representative cross-section of state-of-the-art generation techniques behaves when applied to the generation of synthetic financial statements. We report which methods we found to be genuinely useful in this domain and under which regimes, spanning GAN-, VAE-, Diffusion- and LLM-based generators. Alongside these established baselines, we investigate Bayesian Networks (BNs)~\cite{pearl1988probabilistic}. Unlike deep generative models, BNs require more adaptation to be applied here---their graph structure must be defined and their conditionals tailored to the nature of the data---but this is precisely what makes them attractive: they encode the joint distribution as a Directed Acyclic Graph (DAG) whose edges can be shaped by domain knowledge, so that dependencies between line items are made explicit, deterministic accounting relationships can be embedded by construction, and the graphical structure natively supports evidence-conditioned inference and ``what if?'' simulation~\cite{pearl2009causality}. Our findings are mixed.
On unconditional distributional fidelity, strong deep generative baselines remain competitive or better. However, BNs offer clear advantages in transition modeling, conditioned-generation and ``what if?'' analysis while being more interpretable.


An additional contribution is the shared pre-processing framework. Financial statements are hard to model directly, so much of our progress came from a careful pre-processing pipeline and exploratory analysis on a large real dataset. We handled zero-inflated line items, normalized distributions across different scales, and added variables to encode accounting constraints. This shared, technique-agnostic data representation enables fair comparison between generators and is as important as the generator itself for producing quality synthetic statements.

In summary, this paper (i) frames synthetic financial statement generation as a robustness question rather than a single-model proposal, comparing established generation techniques and clarifying where each one is useful; (ii) contributes a reusable pre-processing and analysis pipeline tailored to the structure of financial statements, including zero-inflation handling and accounting-constraint enforcement; and (iii) gives particular attention to Bayesian Networks, which demand more adaptation to capture domain knowledge and the nature of the data but reward it with a domain-friendly and controllable model. We also characterize their strengths in interpretability, transition modeling, conditioned-generation and``what if?'' simulation, as well as their limitations relative to deep generative baselines.

\section{Related Work}
\label{sec:related}

\subsection{Synthetic Tabular Data Generation}

Classical approaches to synthetic data generation include bootstrap resampling~\cite{efron1979bootstrap}, kernel density estimation~\cite{silverman1998density} and copula-based simulation~\cite{nelsen2006introduction}. These methods offer transparency and statistical guarantees, but struggle with high-dimensional dependencies.

Bayesian Networks~\cite{pearl1988probabilistic} have been used for synthetic data generation due to their ability to explicitly model multivariate dependencies via a directed acyclic graph. PrivBayes~\cite{zhang2017privbayes} and DataSynthesizer~\cite{ping2017datasynthesizer} add differential privacy guarantees on top of BN-based synthetic data generation. Synthsonic~\cite{baak2022synthsonic} introduces a hybrid approach with results comparable to deep generative models. Or even in the medical field to model medical patient data~\cite{tucker2020generating}.

Deep generative models now dominate the field~\cite{bauer2024comprehensive, fonseca2023tabular}. GANs (CTGAN~\cite{xu2019modeling}), VAEs~\cite{kingma2014auto}, and diffusion models (TabDDPM~\cite{kotelnikov2023tabddpm}, CoDi~\cite{lee2023codi}, TabSyn~\cite{zhang2024tabsyn}, TabDiff~\cite{shi2025tabdiff}) progressively improve fidelity on tabular benchmarks. GOGGLE~\cite{liu2023goggle} bridges structure-aware and deep generative approaches via a learned relational graph. ForestDiffusion~\cite{jolicoeurmartineau2024forest} replaces the score network with gradient-boosted trees and supports conditional generation natively. LLM-based methods~\cite{borisov2023language, seedat2024curated, long2024llms} serialize rows as text and generate via fine-tuned or prompted transformers.

Deep generative models excel in benchmark metrics but lack transparency and require retraining for conditional queries. Bayesian Network (BN) approaches offer interpretability and flexible conditional/interventional analysis, but may fall short in raw fidelity compared to deep models. This paper aims to clearly map these trade-offs on financial statement data, rather than identifying one superior method.

\subsection{Synthetic Data Generation in Finance}
Finance is still an under-explored field for synthetic data generation, which mainly focus on time-series generation~\cite{assefa2020generating, potluru2024synthetic}. Traditional approaches rely on stochastic processes (GBM, GARCH) and Monte Carlo simulation for asset returns and risk modeling.

Modern techniques such as deep generative models have been applied primarily to financial time series and transaction-level data. Quant GANs~\cite{wiese2020quant} generate stock price paths capturing heavy tails and volatility clustering. FinDiff~\cite{sattarov2023findiff} uses diffusion models for mixed-type financial tabular data such as fund holdings and derivatives. ABIDES~\cite{byrd2019abides} generates synthetic market microstructure data via multi-agent simulation, and \citet{coletta2023constrained} propose constrained diffusion models for financial time series that incorporate domain constraints (e.g., regulatory stress-test scenarios) during generation.

These approaches focus on either time series (returns, prices) or flat tabular records (transactions, credit attributes), without addressing the structured, multi-statement nature of financial reporting.

\subsection{Financial Statement Modeling}

The vast majority of quantitative work on financial statements is discriminative: predicting targets such as bankruptcy~\cite{altman1968financial, barboza2017machine}, fraud~\cite{beneish1999detection, craja2020deep}, earnings changes~\cite{van2021machine}, or profitability~\cite{yang2026text} from reported data, without modeling the data-generating process itself.
Financial statement forecasting relies on deterministic pro-forma models where analysts manually specify assumptions and propagate them through accounting identities, where even well-trained financial analysts may make notable forecasting errors~\cite{chopra1998why}. Machine learning approaches have attempted time-series multi-step forecasting of individual line items at scale~\cite{papadimitriou2020multi, cao2023large}, but predict each variable independently without imposing accounting constraints or cross-statement coherence.
To our knowledge, no existing approach learns the joint distribution over financial statement variables to produce complete, internally-consistent synthetic statements and neither systematically benchmarks modern generation techniques on complete financial statements.

\section{Background}

\subsection{Financial Statements as Structured Vectors}

Financial statements are standardized records that communicate the financial position and performance of a business entity. In conventional reporting, they are organized around three principal documents: the \textit{balance sheet}, which provides a snapshot of assets, liabilities, and equity at the end of the reporting time; the \textit{income statement}, which summarizes revenues, expenses, and net income over a reporting period; and the \textit{cash flow statement}, which tracks cash inflows and outflows across operating, investing, and financing activities. Together, these documents encode a rich and structured description of a company's financial health, with numerous inter-dependencies among their constituent line items.

We represent each financial statement as a fixed-length numerical vector. Let $\mathcal{F} = \{f_1, \ldots, f_d\}$ be the set of all financial fields considered across the three statements. A single reporting instance is then represented as: $\mathbf{x} = (x_1, x_2, \ldots, x_d) \in \mathbb{R}^d$,
where each component $x_i$ corresponds to the value of field $f_i$. 
A dataset of $N$ statements is represented as a matrix $\mathbf{X} \in \mathbb{R}^{N \times d}$. This flat vector representation is deliberately generic: it is the common interface on which every generation technique considered in this paper operates, which makes the different methods directly comparable on the same data.

\subsection{Bayesian Networks}

Among the generation techniques we study, Bayesian Networks demand the most adaptation: their structure must encode domain knowledge and their conditionals the nature of the data. This same effort is what makes them transparent and controllable, which is why we give them particular attention throughout the paper.

A Bayesian Network (BN)~\cite{pearl1988probabilistic} is a probabilistic graphical model that encodes a joint distribution over random variables $\mathcal{X} = \{X_1, \ldots, X_n\}$ via a Directed Acyclic Graph (DAG) $\mathcal{G}$. Each node represents a variable and each directed edge encodes a direct probabilistic dependency. Under the local Markov condition, each variable is conditionally independent of its non-descendants given its parents $\text{Pa}(X_i)$. This fact allows to represent the joint probability distribution of all variables as:
\begin{equation}
    P(X_1, \ldots, X_n) = \prod_{i=1}^{n} P\!\left(X_i \mid \text{Pa}(X_i)\right).
\end{equation}
We assume that each conditional probability distribution (CPD) $P(X_i \mid \text{Pa}(X_i))$ follows a parametric distribution $p(x_i; \boldsymbol{\phi}_i)$ from a chosen family, where the distribution parameters $\boldsymbol{\phi}_i$ are not fixed constants, but are themselves functions of the parent values:
\begin{equation}
\boldsymbol{\phi}_i = g_i\!\left(\text{Pa}(X_i)\right),
\end{equation}
with $g_i$ being a flexible regression model. When a field has no parents ($\text{Pa}(X_i) = \emptyset$), its parameters $\boldsymbol{\phi}_i$ reduce to constants fitted from data, so its CPD becomes the marginal (prior) distribution $p(x_i; \boldsymbol{\phi}_i)$ of the field.
The graph structure $\mathcal{G}$ can be obtained in several ways: score-based methods search over DAGs using a scoring function that balances fit and complexity~\cite{cooper1992bayesian, heckerman1995learning}, either via combinatorial heuristics or gradient descent~\cite{zheng2018dags}; and constraint-based methods such as the PC algorithm exploit conditional independence tests to recover the graph structure~\cite{spirtes2000causation}. Alternatively, $\mathcal{G}$ can be constructed using domain-specific knowledge, encoding known relationships between variables as directed edges, or through a combination of data-driven and expert-guided approaches. Once the structure is fixed, each $g_i$ is fitted independently by maximum likelihood on a dataset $\mathcal{D} = \{\mathbf{x}^{(m)}\}_{m=1}^{N}$ of observed instances.

As functions $g_i$ are flexible and non-conjugate, the joint distribution no longer has a closed form and exact inference becomes intractable. In this setting, inference is performed via \textit{ancestral sampling}: variables are visited in a topological ordering $\pi$ of $\mathcal{G}$, and each variable is sampled from its local conditional distribution with parameters evaluated at the already-sampled parent values,
\begin{equation}
    x_{\pi(i)} \sim p\!\left(x_{\pi(i)};\; g_{\pi(i)}\!\left(\text{Pa}(X_{\pi(i)})\right)\right),
    \quad i = 1, \ldots, n.
\end{equation}
Once all variables have been sampled, the procedure yields a complete and internally consistent state of the network.

A Dynamic Bayesian Network (DBN)~\cite{dean1989model} is a special case of a Bayesian Network that models temporal relationships by unrolling the graphical structure across time slices, one per reporting period. It combines \textit{intra-slice} edges, which capture dependencies within a period, and \textit{inter-slice} edges, which link a period to previous ones. Under a stationarity assumption, these conditional distributions are shared across slices, so a compact model over two consecutive slices describes sequences of arbitrary length.

\section{Data and Pre-processing}
\label{sec:data}

This section describes the dataset and the agnostic pre-processing pipeline shared by all methods in Sections~\ref{sec:generator} and~\ref{sec:techniques}. Keeping this representation common across techniques is what makes the comparison in Section~\ref{sec:evaluation} fair.

\subsection{Dataset}
\label{sec:dataset}

We use a dataset of real financial statements sourced from company filings. The dataset comes from FactSet, that pack multi-year points and standardize fields naming. From the full set of reported items we select $d = 54$ balance-sheet and income-statement fields as the core variables.
The remaining statement fields are not modeled directly but \textit{derived} from these 54 via accounting identities (see Section~\ref{sec:aux-det}). Each instance is a complete statement for a single company-year, and consecutive company-years form the $(t_0, t_1)$ pairs used to study temporal transitions. The final dataset contains 24.4k instances.

To create the dataset, we limit the provided sample to reporting periods from 2021 onward to avoid a structural break from the adoption of IFRS 16 (effective 2019), a major change, specially in lease accounting. Using only post‑IFRS 16 statements improves comparability and avoids mixing financials prepared under different accounting regimes. This is also appropriate for synthetic-data applications, where users may prefer models that reproduce current accounting standards. We also exclude financial institutions by filtering for sector, as their statements differ from those of other industries.


\subsection{Handling Zero-Inflated Distributions}
\label{sec:zero-inflation}

Many line items are heavily zero-inflated: items such as \textit{impairment losses} or \textit{intangible assets} are often exactly zero for a large fraction of companies, producing a point mass at zero alongside a continuous distribution over the non-zero regime. Standard parametric and neural models struggle to fit this mixture directly.
To address this, we adopt a two-component representation inspired by zero-inflated mixture models~\cite{aitchison1955}. For each zero-inflated variable $X$ we introduce:
\begin{itemize}
    \item An \textbf{activation field} $X_{\delta} \in \{0,1\}$ indicating whether the variable is active (non-zero);
    \item A \textbf{magnitude field} $X$ representing the continuous value conditional on activation.
\end{itemize}
This decomposition cleanly separates the mechanism determining \textit{whether} an item occurs from the one determining \textit{how much}. It is a property of the data representation rather than of any single model: the domain-aware generator enforces it structurally (Section~\ref{sec:generator}), while the baseline generators consume the explicit activation columns and recombine them at sampling time (Section~\ref{sec:techniques-activations} and Appendix~\ref{sec:supp-activations}). Downstream evaluation always operates on the magnitude-only schema
\begin{equation}
    \hat{x}_d = \tilde{x}_d \cdot \mathbf{1}\!\left[\tilde{a}_d \geq 0.5\right],
    \label{eq:activation-postproc}
\end{equation}
where $\tilde{x}_d$ and $\tilde{a}_d$ are the generated magnitude and activation of field $d$, so all techniques are scored on the same reconstructed statements.

\subsection{Normalization and Transformations}
\label{sec:normalization}

Prior to modeling, continuous fields undergo pre-processing to improve numerical stability and distributional fit including normalization and outlier handling. For normalization we apply logarithmic-family transformations, with the variant chosen according to the value domain of each field:
\begin{itemize}
    \item \textbf{Log}: $\log(X)$ for strictly positive variables;
    \item \textbf{Log1p}: $\log(1 + X)$ for non-negative variables that may contain zeros;
    \item \textbf{Arcsinh}: $\operatorname{arcsinh}(X)$ for variables that can be negative.
\end{itemize}
These transformations reduce skewness and stabilize variance across orders of magnitude, which improves the fit of Gaussian-based conditionals. All transformations are invertible, so generated values are mapped back to the original scale before delivering the output.

\subsection{Accounting Identities}
\label{sec:aux-det}

Many statement fields are fixed by exact accounting identities: a field is a deterministic formula of others (e.g., \textit{gross income} as \textit{revenue} minus \textit{cost of goods sold}; \textit{total assets} as the sum of their constituents). Rather than letting a generator produce them stochastically, we treat them through their identities, which can be of two types:
\begin{itemize}
 \item \textbf{Derived fields}: Computed in post-processing from the generated base fields. This adds 47 fields to form a complete financial statement with 101 total fields.

\item \textbf{Deterministic nodes}: Computed inside of the generator, which evaluates its formula on the already-sampled operands and flows the result to downstream children.

\end{itemize}
In our scenario, the $d = 54$ fields mentioned earlier are the ones sampled, and the rest of the 47 fields will fall under this categorization of deterministic or derived fields, composing a total of 101 nodes per year report. Only the Bayesian Network covers the deterministic nodes in our scenario.

\section{The Bayesian-Network Generator}
\label{sec:generator}

Bayesian Networks cannot be used as general-purpose tabular data generators; their structure and conditional probability distributions must be learned from data and may be complemented with domain knowledge. Here, we describe how to learn the network structure and model its CPDs using financial statements data. Our generator uses two BNs operating on the shared representation from Section~\ref{sec:data}: a \textit{base network} that models the joint distribution of financial variables for a single period, and a Dynamic Bayesian Network (DBN) \textit{transition network} that captures temporal dynamics between consecutive reporting periods.

\subsection{Network Structure and Learning}

The BN structural design is a map of the financial statement mechanisms.  It encodes the model's assumptions about direct relationships versus indirect effects among variables.  The zero-inflation decomposition and deterministic nodes introduced in Section~\ref{sec:data} are realized here as structural elements of the DAG: each activation field $X_{\delta}$ has a directed edge to its magnitude field $X$ and deterministic nodes are computed from their operands via their formula.
The structure is learned with a hybrid pipeline that combines constraint and score-based algorithms with expert review:
\begin{enumerate}
    \item \textit{Skeleton discovery} via the PC algorithm with Pillai's trace test for mixed discrete--continuous independence~\cite{spirtes2000causation,ankan2022simpleunifiedapproachtesting}.
    \item \textit{Edge orientation} using Hill Climbing with BIC scoring under conditional Gaussian assumptions~\cite{heckerman1995learning}.
    \item \textit{Expert knowledge review} to verify, add or remove edges and directions. This is injected in (a) previous steps via required edges list and forbidden edges list passed to the algorithms; or as new edges as a post-process curation proposed by the expert.
\end{enumerate}
In the transition network, each variable (besides the \textit{intra-slice} edges) carries a temporal-persistence \textit{inter-slice} edge $X_{t_0} \rightarrow X_{t_1}$, and variables with an activation field additionally receive $X_{\delta,t_0} \rightarrow X_{\delta,t_1}$ and $X_{t_0} \rightarrow X_{\delta,t_1}$, capturing that past values and past activation status are strong predictors of future states.

\subsection{Probabilistic Modeling}

Given the fixed DAG, each CPD $P(X_i \mid \text{Pa}(X_i))$ is fitted independently by maximum likelihood, exploiting the conditional-independence factorization of the BN. We support two distribution families. The Bernoulli distribution for binary activation variables and Mixture Density Networks (MDNs)~\cite{bishop1994mixture} for continuous ones. The Bernoulli distribution parameters are modeled as functions of the parent values using Generalized Additive Models (GAMs)~\cite{hastie1986generalized}. MDNs predict all mixture parameters directly with a small feedforward network, which captures the non-linear, multimodal conditionals of the data. Global parameters (e.g., MDN component count via BIC) are estimated separately. For variables with an activation field, magnitude CPDs are trained only on active ($X_\delta = 1$) observations so that the learned conditionals represent the non-zero regime.

\subsection{Sampling and Inference}  \label{sampling-bn}

With CPDs in place, generation reduces to sampling from the joint distribution defined by the BN, $P(X_1, \ldots, X_d) = \prod_i P(X_i \mid \text{Pa}(X_i))$. The strategy depends on whether the user imposes conditions (\textit{evidence}) on the statement and, if so, on where the constrained variables sit in the DAG.

\textbf{Direct sampling.} In scenarios with no evidence we use \textit{ancestral sampling}~\cite{koller2009probabilistic}: variables are visited in topological order, so that by the time a variable is reached all its parents already have a value, and it is drawn from its CPD given those values. For zero-inflated fields, the activation $X_\delta$ is drawn first; if it is $0$ the magnitude is set to zero, otherwise it is drawn from the magnitude CPD learned on the active regime. Deterministic nodes are not sampled but computed from their operands as soon as these are available, so accounting identities hold by construction. Each statement is obtained in a single pass, in time linear in the number of variables. Multi-period trajectories $\{Y_0, \ldots, Y_N\}$ are generated by sampling $Y_0$ from the base network and then applying the transition network recursively, each step drawing the $t_1$ slice given the previous period as $t_0$.

\textbf{Evidence-conditioned sampling.} In practice, the user may want a statement that satisfies imposed conditions. We handle \textit{point constraints} (e.g., fixing annual \textit{revenue} at \$500M) and \textit{trajectory constraints} across the transition network (e.g., a target \textit{revenue} growth rate (CAGR), which is translated into a per-year target value injected as $t_1$ evidence at each step). Evidence is easy to honour when it lies upstream in the DAG and harder when it lies downstream, so we distinguish two cases.

For \textbf{forward evidence}---variables without parents, or whose parents are themselves fixed---ancestral sampling proceeds as usual with the evidence variables clamped to their values: their descendants are then naturally drawn consistently with them. For instance, in the transition network all $t_0$ variables are roots, so conditioning on a full or partial year-$k$ statement only requires clamping it and sampling $t_1$.

For \textbf{backward evidence}---variables with at least one stochastic, not-yet-sampled parent---clamping is not enough. Ancestral sampling would draw the parents from their own distribution, ignoring the constraint below them, and could produce incoherent statements. For example, if \textit{interest expense} is fixed at \$20M but its parent \textit{long-term debt} is sampled freely as \$50M, the result is a company paying an implausible 40\% interest rate. The ancestors must therefore be adjusted so that they \emph{explain} the evidence. We handle this with a three-phase procedure:
\begin{enumerate}
    \item \textbf{Initialization.} Draw an initial ancestral sample with all evidence clamped. This gives a complete, though possibly inconsistent, configuration of the network to start from.
    \item \textbf{Ancestor adjustment.} Compute a Maximum A Posteriori (MAP) estimate of the ancestors of the backward evidence using Iterated Conditional Modes (ICM)~\cite{besag1986statistical}. ICM sweeps over the free ancestors in topological order and updates one variable at a time, holding the rest fixed, to the value that maximizes its local score: its own CPD plus the CPDs of its children,
    \begin{equation}
        \hat{X}_i = \argmax_{x_i} \left[ \log P(x_i \mid \text{Pa}(X_i)) + \sum_{C \in \text{Ch}(X_i) \cap \mathcal{S}} \log P(C \mid \text{Pa}(C)) \right].
    \end{equation}
    The first term keeps $X_i$ plausible given its own parents, while the second rewards values under which the children, and ultimately the evidence, are likely. Continuous variables are optimized with a bounded one-dimensional search; for zero-inflated fields both the inactive and the best active option are compared, and deterministic nodes are recomputed after every update. Sweeps are repeated until the configuration stops changing or a maximum number of sweeps is reached. The sum is restricted to the scope $\mathcal{S} = \text{Anc}(\mathbf{E}_{\text{bw}}) \cup \mathbf{E}$, i.e., the backward evidence $\mathbf{E}_{\text{bw}}$, its ancestors, and the remaining evidence $\mathbf{E}$. Children outside $\mathcal{S}$ hold only provisional random values from the initialization and will be resampled, so they should not influence the adjustment.
    \item \textbf{Resampling.} Resample the variables outside $\mathcal{S}$ by ancestral sampling, using the evidence and the adjusted ancestors as clamped values. Since MAP returns a single most likely configuration, this step restores stochastic variation in the branches not involved in the constraint.
\end{enumerate}
In the example above, ICM moves \textit{long-term debt} towards a level that makes \$20M of interest expense likely (together with any other ancestors in $\mathcal{S}$), and the resampling step then draws unrelated fields, such as inventories or receivables, freely given the adjusted values. This design keeps fast ancestral sampling for the common forward case and invokes the more expensive MAP inference only on the subgraph affected by backward evidence.

\subsection{``What If?'' simulation}

A distinctive advantage of the transition network is the native support for scenario reasoning. A ``what if?'' query starts from a \emph{specific} company trajectory $\{Y_0, \ldots, Y_N\}$ (generated or real) and asks how its next statements would have looked had some year-$k$ values been different (e.g., \textit{``what if company \emph{Z} had taken on 50\% more long-term debt in year $k$?''}). This differs from evidence-conditioned sampling: conditioning on the new values would draw a \emph{new}, unrelated company consistent with them, whereas a what-if query must keep everything that characterizes company \emph{Z} (e.g., being more profitable or more cost-efficient than comparable peers) and change only what is affected by the tweak.

The procedure below, while not operating on a causal model in the strict interventionist sense, draws direct inspiration from Pearl's three-level framework~\cite{pearl2009causality}. The key idea is to describe each $t_1$ value by \emph{where it falls} within its conditional distribution, i.e., its quantile, which captures the company-specific deviation from what its parents predict. Let $F_{X_i}(\cdot \mid \text{Pa}(X_i))$ denote the conditional cumulative distribution function (CDF) of variable $X_i$ given its parents, and $F^{-1}_{X_i}(\cdot \mid \text{Pa}(X_i))$ its inverse, the conditional quantile function. For a tweak at year $k$ (playing the role of $t_0$, with year $k+1$ as $t_1$), we proceed in three steps:
\begin{enumerate}
    \item \textbf{Abduction.} For each stochastic $t_1$ variable, recover the quantile $U_i = F_{X_i}(y_{i,k+1} \mid \text{Pa}(X_i)_{\text{obs}})$ at which its observed value lies, given the observed parents. $U_i$ acts as the company-specific ``noise'' that is kept fixed.
    \item \textbf{Tweak.} Replace the selected year-$k$ ($t_0$) values with the hypothetical ones.
    \item \textbf{Prediction.} Recompute each $t_1$ variable in topological order at the \emph{same} quantile of its updated conditional distribution, $Y'_{i,k+1} = F^{-1}_{X_i}(U_i \mid \text{Pa}(X_i)')$, and then the deterministic nodes, so that accounting identities hold. The new year $k+1$ statement becomes the $t_0$ of the next transition, and the procedure is chained forward up to year $N$.
\end{enumerate}
Two properties make the procedure well-behaved. First, since all $t_0$ variables are root nodes, any tweak is forward evidence and no ancestors need to be adjusted. Second, a variable that is not a descendant of the tweaked fields keeps its parents and its quantile and is therefore reproduced exactly, so the scenario only modifies what the tweak can actually influence.

\textbf{Example.} Consider a company with \$200M of \textit{long-term debt} in year $k$ that reports \$10M of \textit{interest expense} in year $k+1$. Abduction finds that, given its parents, \$10M lies at quantile $U=0.65$ of the learned conditional distribution: this company pays somewhat more interest than a typical company with the same profile. We now ask: what if its long-term debt in year $k$ had been \$300M? The conditional distribution of interest expense shifts upward, and the prediction step returns its 0.65 quantile, say \$14M, so the company keeps its relative position (paying somewhat more than its peers) under the new debt level. The accounting identities then propagate the extra \$4M of interest expense to pre-tax and net income, while fields that do not depend directly on debt, such as \textit{revenue}, remain unchanged. The resulting year-$k+1$ statement is then used to generate year $k+2$ in the same way.


\section{Generation Techniques}
\label{sec:techniques}

We now present the remaining evaluated generation techniques, based on the state-of-the-art techniques, detailing their use and adaptation for producing complete financial statements.
We benchmark a representative set of modern tabular synthesis methods from the main families discussed in Section~\ref{sec:related}.

Throughout, we consider three generation regimes, and each technique is used and adapted to cover the ones its interface supports when supported:
\begin{itemize}
    \item \textbf{T0}: Unconditional generation of a single-period financial statement.
    \item \textbf{T1 $|$ real T0}: Conditional generation of the next-period statement given an observed real T0 state.
    \item \textbf{Full (T0+T1)}: End-to-end generation of both periods, with T1 conditioned on the freely generated T0.
\end{itemize}

Recent work studied techniques to introduce constraints in synthetic time-series generation~\cite{coletta2023constrained, lugmayr2022repaint}. Supporting generation under evidence requires either an iterative sampler that keeps observed dimensions fixed during generation, or a native conditioning interface (as in BNs and the LLM prompt); the single-shot generators CTGAN and SMOTE offer neither and are thus limited to T0 and Full (CTGAN's $\texttt{condition\_column}$ argument only accepts a single categorical value). For TabDDPM and TabDiff we use a RePaint-style inpainting loop~\cite{lugmayr2022repaint}: at each reverse step, generated dimensions come from the diffusion model, while observed dimensions are replaced by a noisy version of the evidence,
\begin{equation}
    \mathbf{x}_{t-1}
    = \mathbf{m}\odot p_\theta(\mathbf{x}_{t-1}\mid\mathbf{x}_t)
    + (1-\mathbf{m})\odot q(\mathbf{x}_{t-1}\mid\mathbf{x}^{\mathrm{obs}}_0),
    \label{eq:repaint}
\end{equation}
where $\mathbf{x}^{\mathrm{obs}}_0$ is the evidence and $\mathbf{m}$ is a binary mask that selects generated dimensions ($m_j=1$) and observed dimensions ($m_j=0$). We use $N{=}20$ resampling iterations per step and a final exact override of the observed columns. In the T1\,$|$\,real\,T0 regime, the observed dimensions are the real T0 statement and the generated dimensions are T1. TabSyn runs in the latent space of its Transformer VAE, so the RePaint technique cannot be directly applied.

\subsection{Individual Techniques}

\paragraph{CTGAN} A conditional GAN with mode-specific normalization~\cite{xu2019modeling}, run through the official \texttt{ctgan} package for 300 epochs per scenario.

\paragraph{TabDDPM} A Gaussian--multinomial DDPM operating directly on transformed feature vectors~\cite{kotelnikov2023tabddpm}, using an MLP backbone with hidden layers $[1024,2048,2048,1024]$, $T=1000$ diffusion steps, and quantile-transformed inputs; trained for $5{,}000$ steps with learning rate $10^{-3}$ and batch size $4{,}096$.

\paragraph{TabSyn} A two-stage method combining a tokenized column VAE with a latent score-based diffusion model and an EDM sampler~\cite{zhang2024tabsyn}. The VAE is trained for $4{,}000$ epochs and the latent diffusion model for $10{,}000$ epochs, both with learning rate $10^{-3}$ and batch size $4{,}096$.


\paragraph{TabDiff} A unified continuous-time diffusion model that learns per-column noise schedules and handles numerical and categorical features jointly~\cite{shi2025tabdiff}, with an EDM-based power-mean schedule and a stochastic second-order sampler using $50$ sampling steps; trained for $8{,}000$ steps with learning rate $10^{-3}$ and batch size $4{,}096$.


\paragraph{SMOTE} The classical Synthetic Minority Over-sampling Technique~\cite{chawla2002smote}, generating rows by interpolating between $k$-nearest neighbors. It covers only T0 and Full.

\paragraph{LLM} A generator built on Claude Sonnet~4.5 that supports the three regimes, conditioned-generation and ``what if?'' scenarios via prompt design: the model receives a structured prompt specifying all financial fields with human-readable descriptions, the task to be carried out and a small number of real financial statements as few-shot examples.

\subsection{Activation-Aware Adaptation}
\label{sec:techniques-activations}

Following the zero-inflation decomposition of Section~\ref{sec:zero-inflation}, we expose the binary activation fields to every baseline whose interface admits extra columns, either as extra continuous features that we threshold back to $0/1$ after sampling or through the model's own discrete interface. We compare these options against dropping the activations altogether (Appendix~\ref{sec:supp-activations}) and keep the best choice for each generator: SMOTE uses the activations as continuous features and CTGAN through its native discrete interface, whereas the diffusion baselines drop them, since the sharp binary columns hurt their fit and they recover the zeros from the continuous distribution.

\section{Evaluation}
\label{sec:evaluation}

Our evaluation is a comparative study of all techniques. We examine the strengths and weaknesses of each generator described in Sections~\ref{sec:generator} and~\ref{sec:techniques}. We first assess the quality of the generated statements under the three sampling regimes (T0, T1\,$|$\,real\,T0, and Full), then the controllable capabilities of the Bayesian-Network generator: evidence-conditioned generation and ``what if?'' scenarios.

All experiments use the dataset of Section~\ref{sec:dataset}, with the same preprocessing, normalization, and activation decomposition (when applicable) across techniques so that differences reflect the generator's capability. Every generator produces only the core fields. The remaining fields are then recomputed via the accounting identities. Experiments were run on a ml.g5.4xlarge on AWS and each generator samples $5000$ complete financial statements for each scenario. The techniques BN and SMOTE use the CPU, while LLM use an API and CTGAN, TabDDPM, TabSyn and TabDiff use the GPU.

\subsection{Base and Transition Network Quality}
\label{sec:eval-generation}

We evaluate the statistical quality of synthetic financial statements by comparing the marginal distributions of real and synthetic data for each variable. Four metrics are used: mean relative error (MRE) of the means, two-sample Kolmogorov–Smirnov (KS) statistic, Jensen–Shannon divergence (JSD), and Wasserstein distance (WD). KS measures the maximum difference between empirical CDFs; JSD is a symmetric, bounded overlap measure in [0, 1]; WD quantifies the magnitude of the discrepancy. For each regime, we report the mean across all fields per technique.

\begin{table*}[!htbp]
\centering
\caption{Evaluation metrics; small $\pm$ values are bootstrap STDs, except C2ST folds}
\label{tab:unified_evaluation_derived_std}
\begin{tabular}{l cccc c c cc}
\toprule
& \multicolumn{4}{c}{\textbf{Marginal distribution}} & \textbf{Correlation} & & \multicolumn{2}{c}{\textbf{C2ST}} \\
\cmidrule(lr){2-5} \cmidrule(lr){6-6} \cmidrule(lr){8-9}
Scenario & MRE (\%) & KS mean (\%) & JSD mean & WD mean & Mean $|\Delta r|$ (\%) & & AUC (\%) & ms/sample \\
\midrule
\multicolumn{9}{c}{\textbf{T0}} \\
\midrule
BN & 17.33\% {\scriptsize $\pm$ 35.93\%} & 6.93\% {\scriptsize $\pm$ 0.21\%} & 0.0117 {\scriptsize $\pm$ 0.0003} & 0.4417 {\scriptsize $\pm$ 0.0154} & 14.00\% {\scriptsize $\pm$ 0.34\%} & & 72.39\% {\scriptsize $\pm$ 4.65\%} & 1.21 \\
LLM & 374.68\% {\scriptsize $\pm$ 806.27\%} & 68.29\% {\scriptsize $\pm$ 0.21\%} & 0.3987 {\scriptsize $\pm$ 0.0018} & 3.5542 {\scriptsize $\pm$ 0.0123} & 18.83\% {\scriptsize $\pm$ 0.23\%} & & 99.54\% {\scriptsize $\pm$ 0.65\%} & 10868.00 \\
CTGAN & 55.98\% {\scriptsize $\pm$ 104.41\%} & 15.11\% {\scriptsize $\pm$ 0.12\%} & 0.0464 {\scriptsize $\pm$ 0.0006} & 1.0196 {\scriptsize $\pm$ 0.0101} & 16.74\% {\scriptsize $\pm$ 0.31\%} & & 94.98\% {\scriptsize $\pm$ 3.12\%} & 0.21 \\
TabDDPM & 32.79\% {\scriptsize $\pm$ 159.00\%} & 4.52\% {\scriptsize $\pm$ 0.10\%} & 0.0194 {\scriptsize $\pm$ 0.0006} & 0.3812 {\scriptsize $\pm$ 0.0279} & 12.91\% {\scriptsize $\pm$ 0.70\%} & & 70.64\% {\scriptsize $\pm$ 6.34\%} & 3.50 \\
TabSyn & 14.25\% {\scriptsize $\pm$ 79.90\%} & \textbf{4.06\%} {\scriptsize $\pm$ 0.13\%} & 0.0116 {\scriptsize $\pm$ 0.0002} & \textbf{0.1795} {\scriptsize $\pm$ 0.0114} & 4.46\% {\scriptsize $\pm$ 0.33\%} & & \textbf{70.47\%} {\scriptsize $\pm$ 6.27\%} & 1.05 \\
SMOTE & \textbf{10.22\%} {\scriptsize $\pm$ 32.91\%} & 4.59\% {\scriptsize $\pm$ 0.24\%} & \textbf{0.0110} {\scriptsize $\pm$ 0.0003} & 0.2059 {\scriptsize $\pm$ 0.0164} & \textbf{2.11\%} {\scriptsize $\pm$ 0.22\%} & & 71.60\% {\scriptsize $\pm$ 7.01\%} & 2.06 \\
TabDIFF & 10.78\% {\scriptsize $\pm$ 28.85\%} & 5.23\% {\scriptsize $\pm$ 0.16\%} & 0.0136 {\scriptsize $\pm$ 0.0003} & 0.2762 {\scriptsize $\pm$ 0.0155} & 5.41\% {\scriptsize $\pm$ 0.42\%} & & 77.16\% {\scriptsize $\pm$ 5.00\%} & 1.80 \\
\midrule
\multicolumn{9}{c}{\textbf{T1 given T0}} \\
\midrule
BN & \textbf{26.49\%} {\scriptsize $\pm$ 49.95\%} & \textbf{4.17\%} {\scriptsize $\pm$ 0.21\%} & \textbf{0.0114} {\scriptsize $\pm$ 0.0006} & \textbf{0.2493} {\scriptsize $\pm$ 0.0150} & 7.29\% {\scriptsize $\pm$ 0.48\%} & & \textbf{62.00\%} {\scriptsize $\pm$ 4.29\%} & 1.25 \\
LLM & 65.89\% {\scriptsize $\pm$ 567.47\%} & 9.26\% {\scriptsize $\pm$ 0.86\%} & 0.0340 {\scriptsize $\pm$ 0.0016} & 0.4992 {\scriptsize $\pm$ 0.0657} & 9.42\% {\scriptsize $\pm$ 0.98\%} & & 94.73\% {\scriptsize $\pm$ 3.12\%} & 1278.95 \\
TabDDPM & 65.24\% {\scriptsize $\pm$ 341.91\%} & 5.53\% {\scriptsize $\pm$ 0.13\%} & 0.0202 {\scriptsize $\pm$ 0.0004} & 0.4275 {\scriptsize $\pm$ 0.0182} & 11.43\% {\scriptsize $\pm$ 0.64\%} & & 81.69\% {\scriptsize $\pm$ 3.70\%} & 77.32 \\
TabDIFF & 49.70\% {\scriptsize $\pm$ 1944.60\%} & 4.73\% {\scriptsize $\pm$ 0.14\%} & 0.0153 {\scriptsize $\pm$ 0.0003} & 0.3104 {\scriptsize $\pm$ 0.0105} & \textbf{7.01\%} {\scriptsize $\pm$ 0.30\%} & & 74.22\% {\scriptsize $\pm$ 5.52\%} & 20.18 \\
\midrule
\multicolumn{9}{c}{\textbf{T1 (Full T0+T1)}} \\
\midrule
BN & 18.20\% {\scriptsize $\pm$ 659.83\%} & 6.66\% {\scriptsize $\pm$ 0.17\%} & 0.0125 {\scriptsize $\pm$ 0.0003} & 0.4338 {\scriptsize $\pm$ 0.0126} & 14.89\% {\scriptsize $\pm$ 0.32\%} & & \textbf{75.22\%} {\scriptsize $\pm$ 5.75\%} & 2.47 \\
LLM & 355.44\% {\scriptsize $\pm$ 1498.94\%} & 68.21\% {\scriptsize $\pm$ 0.21\%} & 0.4041 {\scriptsize $\pm$ 0.0015} & 3.5682 {\scriptsize $\pm$ 0.0125} & 18.91\% {\scriptsize $\pm$ 0.21\%} & & 99.95\% {\scriptsize $\pm$ 0.06\%} & 20384.76 \\
CTGAN & 100.33\% {\scriptsize $\pm$ 317.77\%} & 18.49\% {\scriptsize $\pm$ 0.16\%} & 0.0613 {\scriptsize $\pm$ 0.0007} & 1.2260 {\scriptsize $\pm$ 0.0098} & 20.84\% {\scriptsize $\pm$ 0.27\%} & & 96.32\% {\scriptsize $\pm$ 1.84\%} & 0.40 \\
TabDDPM & 362.47\% {\scriptsize $\pm$ 874.63\%} & 19.94\% {\scriptsize $\pm$ 0.43\%} & 0.0937 {\scriptsize $\pm$ 0.0020} & 3.1625 {\scriptsize $\pm$ 0.0668} & 16.09\% {\scriptsize $\pm$ 0.22\%} & & 83.90\% {\scriptsize $\pm$ 4.57\%} & 3.62 \\
TabSyn & 20.26\% {\scriptsize $\pm$ 1070.66\%} & 5.39\% {\scriptsize $\pm$ 0.12\%} & 0.0145 {\scriptsize $\pm$ 0.0002} & 0.2590 {\scriptsize $\pm$ 0.0109} & 6.21\% {\scriptsize $\pm$ 0.17\%} & & 79.66\% {\scriptsize $\pm$ 4.67\%} & 1.44 \\
SMOTE & \textbf{10.47\%} {\scriptsize $\pm$ 6.85\%} & \textbf{4.84\%} {\scriptsize $\pm$ 0.31\%} & \textbf{0.0111} {\scriptsize $\pm$ 0.0002} & \textbf{0.1945} {\scriptsize $\pm$ 0.0210} & \textbf{2.49\%} {\scriptsize $\pm$ 0.28\%} & & 77.72\% {\scriptsize $\pm$ 4.97\%} & 3.16 \\
TabDIFF & 19.26\% {\scriptsize $\pm$ 60.95\%} & 5.10\% {\scriptsize $\pm$ 0.11\%} & 0.0131 {\scriptsize $\pm$ 0.0002} & 0.2983 {\scriptsize $\pm$ 0.0099} & 7.66\% {\scriptsize $\pm$ 0.22\%} & & 76.61\% {\scriptsize $\pm$ 4.18\%} & 2.86 \\
\bottomrule
\end{tabular}%
\end{table*}

Preserving pairwise correlations is crucial for internally consistent statements, as accounting relationships create strong dependencies between fields. Therefore, we also compare the Pearson correlation matrices of real and synthetic data using the absolute pairwise difference $|\Delta r|$ over the upper triangle.

To assess how distinguishable synthetic and real samples are in practice, we use the Classifier Two-Sample Test (C2ST): a binary classifier is trained to separate real from synthetic samples. The AUC metric measures separability (50\% = indistinguishable, 100\% = perfectly separable). We train a Random Forest with 100 trees and max depth 10, using stratified cross-validation. Table~\ref{tab:unified_evaluation_derived_std} summarizes results across marginal, correlation, and C2ST experiments.
All metrics refer to complete statements which include derived fields. We estimate the statistical significance of the marginal and correlation metrics via a row bootstrap with 50 resamples, reported as $\pm$ standard deviations.

The main pattern is regime-dependent. In the unconditional T0 setting, diffusion-style generators and SMOTE best match the empirical distribution: TabSyn achieves the lowest KS, WD, and C2ST AUC, while SMOTE excels in MRE, JSD and correlation. This advantage decreases when generation is conditional. For T1 | real T0, BN performs best on most quality metrics while being faster and more cost-efficient than the rest of the GPU-dependent techniques, including the lowest C2ST AUC (62.00\%), indicating its explicit transition model captures temporal dependencies the best. In the Full setting, SMOTE remains strongest on marginal and correlation metrics, but BN produces the least separable samples under C2ST, suggesting a better joint temporal fit despite less accurate marginal metrics.

LLM and CTGAN generators are consistently easy to distinguish from real data, showing near-perfect C2ST AUCs in several regimes. This result highlights that generating plausible individual statements is not enough; it is essential to preserve cross-field dependencies and temporal structure to achieve realistic series of synthetic financial statements. Additionally, the LLM requires several orders of magnitude more time per sample compared to other techniques.


Beyond matching the data distribution, synthetic data should be usable in place of real data for training downstream models. We evaluate this with a missing-value imputation protocol in the spirit of Train-on-Synthetic, Test-on-Real (TSTR)~\cite{esteban2017realvaluedmedicaltimeseries}: for each of 20 core fields (10 from T0 and 10 from T1), we mask one field at a time and fit a gradient-boosted regressor on each generator's synthetic Full data to predict the masked field from all remaining core fields, evaluating on a held-out split of real statements. The results against a model trained on real data can be seen in Table~\ref{tab:tstr_impute}.

\begin{table}[!htbp]
\centering
\caption{Missing-value imputation on full statements.}
\label{tab:tstr_impute}
\begin{tabular}{l r r r}
\toprule
Train data & $R^2$ & MAE & RMSE \\
\midrule
Real & 0.9280 & 0.3836 & 0.7592\\
\midrule
BN & 0.9058 & 0.4580 & 0.8782\\
LLM & -0.0252 & 2.2673 & 3.0027 \\
CTGAN & 0.5188 & 1.4324 & 2.0016 \\
TabDDPM & 0.8670 & 0.5066 & 0.9337 \\
TabSyn & 0.9101 & 0.4476 & 0.8488\\
SMOTE & \textbf{0.9300} & \textbf{0.3840} & \textbf{0.7478} \\
TabDIFF & 0.8945 & 0.4971 & 0.8922\\
\bottomrule
\end{tabular}
\end{table}

The TSTR experiment reinforces the same conclusion. SMOTE slightly exceeds the rest of the techniques thanks to its interpolation mechanism. Among generative models with explicit sampling mechanisms, TabSyn and the BN are close to it and outperform LLM, CTGAN, TabDDPM, and TabDIFF.

\subsection{Evidence and What-If Quality}
\label{sec:eval-control}

In addition to unconditional generation, we evaluate controllable capabilities such as conditioning on user-specified evidence and ``what if?'' hypothetical scenarios. Most techniques support these features only partially or not at all. For those that apply, we quantify their quality using the C2ST and TSTR frameworks.

\subsubsection{Evidence-Conditioned Generation}
\label{sec:eval-evidence}

We assess the generation quality in scenarios where the user specifies evidence on financial statements, focusing on methods that support this feature (BN, LLM, and diffusion models with RePaint). Ten evidence fields were selected based on domain knowledge and include financially actionable variables, such as \textit{accounts receivable} or \textit{long-term debt}. We test whether these added constraints anchor the distribution closer to the real data. The task for the TSTR experiment remains the same as before. C2ST results for this setting are shown in Table~\ref{tab:c2st_evidence_derived}, and TSTR results are presented in Table~\ref{tab:tstr_impute_evidence}.

\begin{table}[!htbp]
\centering
\caption{C2ST --- Evidence-conditioned generation}
\label{tab:c2st_evidence_derived}
\setlength{\tabcolsep}{8pt}
\renewcommand{\arraystretch}{1.25}

\begin{tabular}{l r r r}
\toprule
\textbf{Method} & \textbf{AUC (\%)} & \textbf{$\pm$ Std (\%)} & \textbf{ms/sample} \\
\midrule

\multicolumn{4}{c}{\textbf{T0}} \\
\midrule

BN       & \textbf{72.68\%} & 5.93\% & 232.10 \\
LLM      & 98.84\% & 1.03\%  & 10580.22 \\
TabDDPM  & 78.93\% & 4.29\% &  75.78 \\
TabDIFF  & 74.23\% & 4.17\% &   14.01 \\

\midrule
\multicolumn{4}{c}{\textbf{T1 (Full T0+T1)}} \\
\midrule

BN       & \textbf{76.21\%} & 4.25\% & 232.10 \\
LLM      & 100.00\% & 0.00\%  & 12189.12 \\
TabDDPM  & 100.00\% & 0.00\% &  75.55 \\
TabDIFF  & 100.00\% & 0.00\% &   23.61 \\

\bottomrule
\end{tabular}
\vspace{1em}
\end{table}

\begin{table}[!htbp]
\centering
\caption{TSTR - Evidence-conditioned generation}
\label{tab:tstr_impute_evidence}
\begin{tabular}{l r r r}
\toprule
Train data & $R^2$ & MAE & RMSE \\
\midrule
Real (upper bound) & 0.9280 & 0.3836 & 0.7592 \\
\midrule
BN & \textbf{0.9034} & \textbf{0.4666} & \textbf{0.8898}\\
TabDDPM & 0.8974 & 0.4734 & 0.9151 \\
TabDIFF & 0.8857 & 0.5079 & 0.9170 \\
\bottomrule
\end{tabular}
\end{table}

Conditioning changes the ranking in favor of the BN. For evidence-conditioned T0 generation, all three supported methods remain moderately distinguishable, but the BN is the one performing the best. For the Full T0+T1 setting, the gap is much larger: TabDDPM and TabDIFF reach 100\% AUC, whereas the BN remains below 77\%. The TSTR results show the same ordering, with the BN giving the best $R^2$, MAE, and RMSE among the evidence-conditioned generators. Furthermore, we can observe how the BN increases in latency due to the process required for the backward evidences covered in this experiment (Section \ref{sec:generator}).

\subsubsection{``What If?'' simulation}
\label{sec:eval-whatif}

Finally, we evaluate the realism of ``what if?'' scenarios. Only the LLM (through prompting) and the Bayesian Network (following the abduction–tweak–prediction procedure (Section~\ref{sec:generator})) have this capability. We intervene on the 10 selected actionable variables from the evidence-conditioned experiment, and recompute the implied next period while preserving the nature of the statement. Against real observations, the samples from the BN obtain a C2ST AUC of 76.98\% with a 5.94\% standard deviation and require 1.16 ms/sample, whereas the LLM obtains a 100\% C2ST AUC. The resulting statements from the BN remain far from perfectly separable, suggesting that the BN preserves a realistic transition distribution given the nature of the statements.

\subsection{Computational Cost}
\label{sec:eval-cost}

We also compare the computational and infrastructure cost of each generator (Appendix~\ref{sec:supp-cost}). The deep baselines require GPU instances, more expensive than CPU-only machines, and up to 2.8\,h of training per regime, whereas the BN trains on CPU in under 10\,min per network and samples in about 1\,ms. Under evidence, the diffusion baselines rely on RePaint, which multiplies their sampling cost by roughly an order of magnitude on GPU, whereas the BN only incurs a higher cost (about 230\,ms) for backward constraints, without retraining or extra hardware. The LLM is three to four orders of magnitude slower and billed per token. Overall, the BN offers the lowest total cost for conditional generation and scenario analysis.

\section{Conclusion}

This study targets practitioners looking for effective ways to generate synthetic financial statements for data augmentation or scenario simulation. The experiments show that several methods can produce realistic single-period statements; among them, TabSyn and SMOTE stand out for their strong performance and simplicity. However, the task becomes more challenging when generation must preserve transitions, incorporate evidence, or simulate scenarios. In these settings, the Bayesian Network, modeled to encode financial statement mechanics, is the strongest and most flexible option. While this approach does not replace detailed analyst models for specific companies or industries, it provides a practical baseline when custom modeling resources or large public datasets are limited.

\section*{Disclaimer}
This paper was prepared for informational purposes by the Artificial Intelligence Research group of JPMorgan Chase \& Co. and its affiliates ("JP Morgan'') and is not a product of the Research Department of JP Morgan. JP Morgan makes no representation and warranty whatsoever and disclaims all liability, for the completeness, accuracy or reliability of the information contained herein. This document is not intended as investment research or investment advice, or a recommendation, offer or solicitation for the purchase or sale of any security, financial instrument, financial product or service, or to be used in any way for evaluating the merits of participating in any transaction, and shall not constitute a solicitation under any jurisdiction or to any person, if such solicitation under such jurisdiction or to such person would be unlawful.

© 2026 JPMorgan Chase \& Co. All rights reserved


\bibliographystyle{ACM-Reference-Format}
\bibliography{bib}

\appendix

\section{Activation Handling in the Baseline Generators}
\label{sec:supp-activations}

Section~\ref{sec:zero-inflation} pairs every zero-inflated magnitude field $X$ with a binary activation field $X_\delta\in\{0,1\}$. For a fair comparison we expose the same signal to every baseline whose interface admits extra columns---all except the LLM, which neither trains nor explicitly models the feature distributions and instead reproduces the zero-inflated structure directly from the prompt. The adapted methods are fit on the augmented vector $[a_1,\dots,a_D,\,x_1,\dots,x_D]$\footnote{Since the inputs are already log-normalized upstream, whenever activations are included we disable each baseline's internal quantile transform (QT), which would otherwise distort the binary indicators.} and their outputs are mapped back with Eq.~\eqref{eq:activation-postproc}, discarding $\tilde{a}_d$, so downstream evaluation sees the same magnitude-only schema as the unadapted runs and as the BN/LLM outputs. In the conditional T1\,$|$\,real\,T0 regime the indicators inherit the $\_$T0\,/\,$\_$T1 suffix convention so the RePaint mask of Eq.~\eqref{eq:repaint} covers them. Here we compare the three regimes we implemented and motivate the choice made in Section~\ref{sec:techniques-activations}.

\paragraph{Regimes.} For each baseline that admits extra columns we consider:
\begin{itemize}
    \item \textbf{No activations.} The activation columns are dropped and the generator models only the magnitude fields. Zeros must then be reproduced implicitly from the continuous distribution, which the log-family transforms map far from the bulk of the mass.
    \item \textbf{Continuous.} Each indicator is appended as an extra numerical feature taking values in $\{0.0,1.0\}$ and is modeled jointly with the magnitudes; after sampling, Eq.~\eqref{eq:activation-postproc} snaps the residual noise back onto the binary support and gates the paired magnitude. This mode is available for every technique with a continuous or numerical interface (CTGAN, TabDDPM, TabSyn, TabDiff, SMOTE).
    \item \textbf{Native.} The indicators are declared to the model through each framework's own dedicated discrete interface, rather than smuggled in as generic continuous features: multinomial diffusion for TabDDPM, categorical embeddings / per-column categorical schedules for TabSyn and TabDiff, and the conditional generator with one-hot encoding and Gumbel-softmax outputs for CTGAN. The underlying mechanism differs in strength: the diffusion baselines and CTGAN place a genuine categorical likelihood on the indicators. SMOTE, which only interpolates numerical features, has no native regime.
\end{itemize}
Since all three regimes are scored on the same schema, the comparison isolates the effect of how activations are represented during generation.

\paragraph{Results.} Table~\ref{tab:supp-activations} reports the classifier two-sample test (C2ST AUC, lower is better) for each regime, in both the T0 and the Full (T0+T1) settings. The effect is strongly method-dependent. CTGAN improves markedly when the activations are present: without them it is almost always distinguishable from real data ($\approx 100\%$ AUC), because its mode-specific normalization and conditional generator are built for near-degenerate columns and use the explicit indicator to reproduce the spike of exact zeros; it does best with the native discrete interface. SMOTE also sees a benefit thanks to the inclusion of the activations. The diffusion baselines (TabDDPM, TabSyn, TabDiff) behave the opposite way: their Gaussian denoising is meant for smooth continuous targets, so the sharp $\{0,1\}$ indicators create low-entropy modes that are hard to denoise and distort the learned covariance, degrading the fit relative to simply dropping them.

\begin{table*}[!htbp]
\centering
\caption{Effect of the activation-handling regime on generation quality (C2ST AUC \%, lower is better).}
\label{tab:supp-activations}
\begin{tabular}{l r r r}
\toprule
Technique & No activations & Continuous & Native \\
\midrule
\multicolumn{4}{c}{\textbf{T0}} \\
\midrule
CTGAN      & 99.96\% & 97.23\% & 94.98\% \\
TabDDPM    & 70.64\% & 86.09\% & 100\% \\
TabSyn     & 70.47\% & 79.59\% & 72.68\% \\
SMOTE      & 72.90\% & 71.60\% & --.--\% \\
TabDiff    & 77.16\% & 94.34\% & 82.35\% \\
\midrule
\multicolumn{4}{c}{\textbf{T1 (Full T0+T1)}} \\
\midrule
CTGAN      & 100.00\% & 97.61\% & 96.32\% \\
TabDDPM    & 83.90\% & 99.91\% & 100\% \\
TabSyn     & 79.66\% & 97.58\% & 82.52\% \\
SMOTE      & 77.90\% & 77.72\% & --.--\% \\
TabDiff    & 76.61\% & 96.66\% & 89.38\% \\
\bottomrule
\end{tabular}
\end{table*}

\section{Computational Cost}
\label{sec:supp-cost}

Beyond sample quality, the cost of training and sampling determines which generator is practical for repeated, large-scale use. Table~\ref{tab:compute_cost} summarizes wall-clock training times on the ml.g5.4xlarge instance (one NVIDIA A10G GPU with 24\,GB, 16 vCPUs, 64\,GB RAM) together with the sampling cost of unconditional and evidence-conditioned generation.

\begin{table}[!htbp]
\centering
\caption{Computational cost: training wall-clock time (min) and sampling time (ms per statement). For the BN, T0 refers to the base network and Full to the transition network.}
\label{tab:compute_cost}
\small
\setlength{\tabcolsep}{3.5pt}
\begin{tabular}{l c rr rr}
\toprule
& & \multicolumn{2}{c}{\textbf{Training}} & \multicolumn{2}{c}{\textbf{Sampling}} \\
\cmidrule(lr){3-4} \cmidrule(lr){5-6}
Method & Device & T0 & Full & T0 & Evidence \\
\midrule
BN & CPU & 7.3 & 9.0 & 1.21 & 232.10 \\
SMOTE & CPU & -- & -- & 2.06 & -- \\
CTGAN & GPU & 26.2 & 50.0 & 0.21 & -- \\
TabDDPM & GPU & 2.3 & 2.3 & 3.50 & 75.78 \\
TabSyn & GPU & 58.0 & 92.4 & 1.05 & -- \\
TabDiff & GPU & 102.3 & 169.2 & 1.80 & 14.01 \\
LLM & API & -- & -- & 10868 & 10580 \\
\bottomrule
\end{tabular}
\end{table}

\textbf{Training.} The deep generative baselines require a GPU and a separate model for each regime. GPU instances are considerably more expensive to provision than CPU-only machines, so their cost is driven not only by training time but also by the hardware they must run on. TabDiff is the most expensive, taking about 1.7\,h for T0 and 2.8\,h for Full, followed by TabSyn (1.0\,h and 1.5\,h) and CTGAN (26 and 50\,min). TabDDPM trains in about 2\,min because of its short $5{,}000$-step schedule. This cost is paid again whenever the data, the set of fields, or the preprocessing changes. It also grows with the number of columns: adding the activation fields to TabDiff increases its Full training time from 2.8\,h to 5.6\,h when they are encoded as continuous features and to 9.9\,h through its native discrete interface, and TabSyn's from 1.5\,h to roughly 3\,h (Section~\ref{sec:supp-activations}). The BN, in contrast, is trained on CPU in 7.3\,min for the base network and 9.0\,min for the transition network, using a fixed number of $K=3$ mixture components for every MDN. This makes it faster than all GPU baselines except TabDDPM, even though our implementation fits the CPDs sequentially. Structure learning is performed once, and since each CPD is fitted independently given the DAG, fitting is trivially parallelizable and a change in the structure only requires refitting the CPDs of the affected nodes. The resulting models are also small (1.2\,MB for the base network and 2.2\,MB for the transition network). The expert review of the DAG adds human effort rather than compute, but it is a one-off cost that is reused across all generation regimes. Finally, SMOTE has no training phase at all: as a non-parametric method that interpolates between nearest neighbors of the real records, its whole cost is incurred at sampling time on CPU (about 2\,ms per statement). This makes it the cheapest option, but it only covers the T0 and Full regimes and supports neither conditioning on a real T0 nor user-specified evidence.

\textbf{Sampling.} Except for the LLM, all generators produce a statement in a few milliseconds. BN ancestral sampling runs at about 1\,ms per statement on CPU, on par with GPU-based diffusion samplers, and ``what if?'' queries cost a similar 1.16\,ms. Conditioning is where the costs diverge. Diffusion baselines rely on RePaint at sampling time, which multiplies their cost by roughly an order of magnitude (e.g., from 3.50 to 77.32\,ms for TabDDPM in T1\,$|$\,real\,T0) and is unavailable for TabSyn and CTGAN. In the BN, forward evidence keeps the cost of plain ancestral sampling, whereas backward evidence triggers ICM and raises it to about 230\,ms per statement. This is slower than RePaint, but it runs on CPU, requires no retraining or additional hardware, and the expensive path is only taken when the constraint actually lies downstream in the DAG.

\textbf{LLM.} The LLM needs no training or local infrastructure, but generation is three to four orders of magnitude slower than the other methods (about 11\,s per T0 statement and 20\,s per Full trajectory). Producing the $5{,}000$ statements of each regime required about 15\,h of API time for T0, 1.8\,h for T1\,$|$\,real\,T0, and 28\,h for Full, plus about 17\,h for the ``what if?'' experiment. In addition, its monetary cost is charged per token and grows linearly with the number of generated statements, which makes it the least scalable option for data augmentation.

Overall, the BN offers the lowest total cost of ownership for the use cases targeted in this paper: it needs no GPU, is trained once for all regimes, and supports conditioning and scenario analysis at interactive speed, whereas the deep baselines trade higher training and infrastructure cost for stronger unconditional fidelity.

\end{document}